\PassOptionsToPackage{table}{xcolor}
\documentclass[10pt,twocolumn,letterpaper]{article}

\usepackage[pagenumbers]{cvpr}
\usepackage[T1]{fontenc}
\usepackage{microtype}
\usepackage{graphicx,xcolor}
\usepackage{array,booktabs,multirow,tabularx}
\definecolor{acegroupbg}{gray}{0.93}

\usepackage{booktabs}
\usepackage{multirow}
\usepackage{graphicx}
\usepackage{array}
\newcommand{\gamehead}[2]{\raisebox{-0.2em}{#1}\hspace{0.3em}#2}

\definecolor{cvprblue}{rgb}{0.21,0.49,0.74}
\usepackage[pagebackref,breaklinks,colorlinks,allcolors=cvprblue]{hyperref}
\hypersetup{
  pdftitle={AcePlayer: A Generalist 3D Game Player via Action-Conditioned Embedding Prediction of Scene Dynamics},
  pdfauthor={Ruoxuan Zhang, Kailing Li, Zheyuan Zhou, Boyang Chu, Yingshan Lei, Zhengguang Wang, Chenghao Yu, Xiaoyu Zhou, Hongxia Xie, Liang Du, Zixun Sun}
}
\def\confName{CVPR}
\def\confYear{2027}

\title{AcePlayer: A Generalist 3D Game Player via Action-Conditioned\\
Embedding Prediction of Scene Dynamics}

\author{Ruoxuan Zhang\textsuperscript{1,2,*}\quad
  Kailing Li\textsuperscript{1,3,*}\quad
  Zheyuan Zhou\textsuperscript{1,*}\quad
  Boyang Chu\textsuperscript{1,*}\quad
  Yingshan Lei\textsuperscript{1}\\
  Zhengguang Wang\textsuperscript{2}\quad
  Chenghao Yu\textsuperscript{2}\quad
  Xiaoyu Zhou\textsuperscript{1}\quad
  Hongxia Xie\textsuperscript{2}\quad
  Liang Du\textsuperscript{1}\quad
  Zixun Sun\textsuperscript{1}\\[0.4em]
  {\small \textsuperscript{1}Tencent\quad
          \textsuperscript{2}Jilin University\quad
          \textsuperscript{3}East China Normal University}\\[0.2em]
  {\small \textsuperscript{*}\,These authors contributed equally.}\\[0.2em]
  {\small \url{https://zhangdaxia22.github.io/AcePlayer/}}}

\begin{document}

\twocolumn[{\renewcommand{\twocolumn}[1][]{#1}\maketitle
  \vspace{-1.8em}
  \begin{center}
    \captionsetup{type=figure}
    \includegraphics[width=\textwidth]{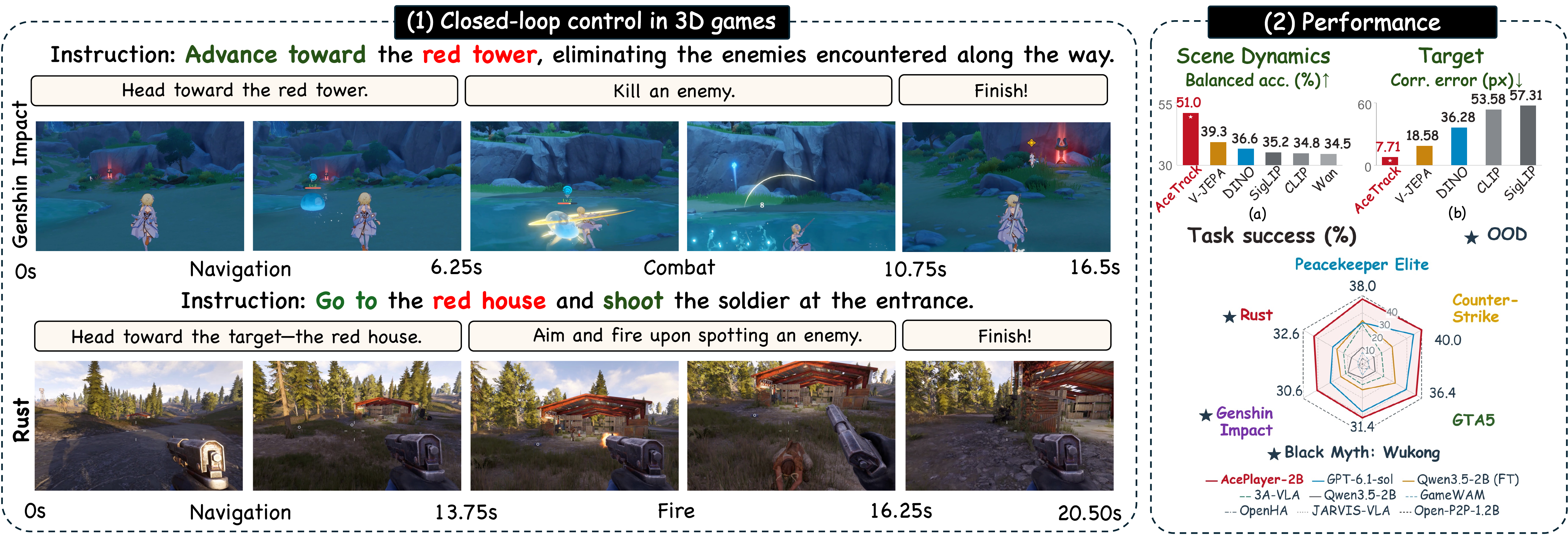}
    \caption{\textbf{Closed-loop control and spatial representation performance of AcePlayer.}
      \textbf{Left:} Closed-loop execution in two unseen out-of-domain (OOD) games: \textit{Rust} and \textit{Genshin Impact}.
      \textbf{Right:} Quantitative evaluations of visual representations and downstream control: \textbf{(2a)} probes action-relevant information associated with scene dynamics in visual encoders (Sec.~4.3); \textbf{(2b)} evaluates cross-frame target localization accuracy in dynamic scenes (detailed in Sec.~4.3); and the bottom radar chart compares closed-loop task success rates across in-domain and unseen OOD ($\star$) games. Additional visualizations are provided in Supplementary Sec.~C.4.}
    \label{fig:teaser}
  \end{center}
  \vspace{0.2em}
}]

\begin{abstract}
Instruction-conditioned control in 3D games requires agents to continuously adapt their actions as viewpoints and target distances change, even when task goals remain unchanged. However, existing methods rely largely on behavioral imitation and semantic alignment, leaving action-induced scene dynamics inadequately represented and limiting precise closed-loop control.
We develop \textbf{AcePlayer}, a lightweight generalist agent that combines a learned spatial encoder with a 2B-parameter language backbone for instruction-conditioned, closed-loop keyboard-and-mouse control.
To learn this spatial encoder, we propose \textbf{AceTrack}, a geometric representation learning framework that couples action-conditioned future feature prediction with joint point trajectory and depth reconstruction.
By decoding these geometric quantities from predicted future features, AceTrack supervises the shared visual encoder to explicitly capture action-induced spatial evolution.
We also propose \textbf{AceAction}, a cross-game dataset comprising 5,979 hours of gameplay and 340.34M actions across 41 games, with verified, temporally aligned hierarchical instructions to support representation learning and policy training.
In closed-loop evaluations, AcePlayer achieves state-of-the-art average success rates among the evaluated methods: 57.2\% on the full MCU benchmark, 38.13\% across three in-domain games (Peacekeeper Elite, Counter-Strike, and GTA5), and 31.53\% across three unseen games (Black Myth: Wukong, Genshin Impact, and Rust).
Representation analysis further shows that AceTrack reduces cross-frame target correspondence error from 18.58 to 7.71 pixels compared with V-JEPA 2.1.
We will publicly release the AceAction dataset and the AcePlayer model.
\end{abstract}

\section{Introduction}

3D games provide diverse and scalable environments for generalist agents~\cite{hu2024survey,xu2024survey,zhang2026towards,zhang2026social,zhang2026mindclaw}. Despite progress in cross-game behavior cloning~\cite{nitrogen,yue2026scaling}, action abstraction~\cite{cai2025rocket,lifshitz2023steve,wang2025openha}, and vision-language-action (VLA) models focused on task semantics~\cite{li2025jarvis,zhou20263avla}, existing agents still struggle to reliably adapt their actions to dynamic environments. Supported by dorsal-stream visual processing~\cite{goodale1992separate} and internal forward models~\cite{wolpert1995internal,duhamel1992updating}, human players intuitively perceive 3D layouts and scene depth. They continually adjust movement, turning, and interaction timing in response to \textit{scene dynamics}, including changes in viewpoint and target distance, even when the task instruction remains unchanged. In contrast, current methods rely largely on behavioral imitation and semantic alignment, leaving a gap between task-level semantic understanding and the ability to track action-induced \textit{scene dynamics} for precise control.

Existing visual pretraining primarily focuses on vision-language semantic alignment~\cite{radford2021learning,zhai2023sigmoid}, visual consistency~\cite{simeoni2025dinov3}, and spatiotemporal prediction~\cite{bardes2024revisiting,assran2025v}, overlooking how low-level keyboard and mouse inputs drive these dynamics. Mouse-controlled viewpoint rotations and character movement change a target's image position and relative depth, guiding the direction, magnitude, and timing of subsequent actions. However, the top-right plots of Fig.~\ref{fig:teaser} show that existing visual encoders struggle to encode scene dynamics information and support stable target localization across viewpoint changes, limiting downstream task success. This motivates our central question:
\emph{How can low-level keyboard-and-mouse actions help us learn visual representations that track scene dynamics for precise closed-loop control?}

To address this gap, we first propose \textbf{AceTrack}, a framework for learning visual representations that track action-induced scene dynamics.
It couples action-conditioned future feature prediction with 3D geometric grounding.
Given historical visual features and fine-grained keyboard-and-mouse actions, AceTrack predicts future features and jointly reconstructs the trajectories and corresponding depths of scene anchor points using offline geometric labels.
The geometric losses supervise the shared visual encoder through these predictions, explicitly targeting action-induced scene dynamics.
Building on this encoder, we develop \textbf{AcePlayer}, a generalist 3D game agent with a 2B-parameter language model for instruction-conditioned control. It performs closed-loop keyboard and mouse control through visual feedback and autoregressive action generation.

For cross-game representation and policy learning, we construct \textbf{AceAction}, covering 41 games, 5,979 hours of gameplay, and 340.34 million keyboard and mouse actions. It provides temporally aligned task, subgoal, and action annotations verified through multiple stages.

   Our contributions are fourfold:
\begin{itemize}
    \item To improve instruction-conditioned control in dynamic 3D games, we develop \textbf{AcePlayer}, a lightweight generalist agent with a 2B-parameter language backbone for closed-loop keyboard-and-mouse interaction.
    \item To capture action-induced 3D scene dynamics, we propose \textbf{AceTrack}, a spatial representation learning framework that couples action-conditioned future feature prediction with 3D geometric grounding via joint anchor trajectory and depth supervision.

    \item To address limited open-source instruction--action supervision across games, we construct \textbf{AceAction}, a large-scale dataset spanning 41 games with verified, temporally aligned annotations for representation and policy learning.
     \item We demonstrate leading average success rates among the compared methods on MCU All (57.2\%), in-domain games (38.13\%), and three unseen games (31.53\%). Complementary representation evaluations show improved target correspondence, point-motion prediction, and depth estimation, while controlled ablations support the contributions of action conditioning and geometric supervision.
\end{itemize}

\section{Related Work}
\label{related_work}

\noindent\textbf{Generalist Gaming Agents.}
NitroGen and Open-P2P learn cross-game policies via large-scale behavior cloning~\cite{nitrogen,yue2026scaling}.
JARVIS-VLA and 3A-VLA strengthen grounding through vision-language post-training and semantic supervision~\cite{li2025jarvis,zhou20263avla}. OpenHA connects planning and control via action abstractions~\cite{wang2025openha}, and GameWAM jointly generates future observations and actions~\cite{guo2026gamewam}.
However, closed-loop 3D gaming requires continuous spatial adaptation as camera rotations, movement, and interactions rapidly shift target positions and depths.
We therefore explicitly optimize visual representations to capture action-induced 3D spatial evolution and scene dynamics.

\noindent\textbf{Predictive and 3D-Aware Visual Representations.}
Masked feature prediction learns self-supervised video representations~\cite{assran2023self,bardes2024revisiting,mur2026v}, with extensions using optical flow, frame differences, or anchored forecasting to retain motion cues~\cite{bardes2023mc,karmann2026motionjepa,wei2026human,cui2026jepa}.
Orthogonally, 3D-aware frameworks leverage VGGT~\cite{wang2025vggt} for multi-view alignment, 3D segmentation, and semantic Gaussian reconstruction~\cite{deng2026selfi,qu2026segvggt,tian2026fleg}.
In embodied domains, latent world models predict future states from executed controls or 3D-aware latent actions in unlabeled videos~\cite{maes2026leworldmodel,miao2026jepa,lin2026jepa,wang2026drive,yang2026lawm3d}.
However, multi-view methods target static reconstruction without action-driven transitions, whereas existing world models lack point-level geometric supervision.
In contrast, AceTrack conditions future embedding prediction on fine-grained keyboard-and-mouse controls and jointly decodes anchor trajectories and depths, grounding representations in 3D spatial evolution for closed-loop gaming control.

\begin{figure*}[t]
    \centering
    \includegraphics[width=0.95\textwidth]
    {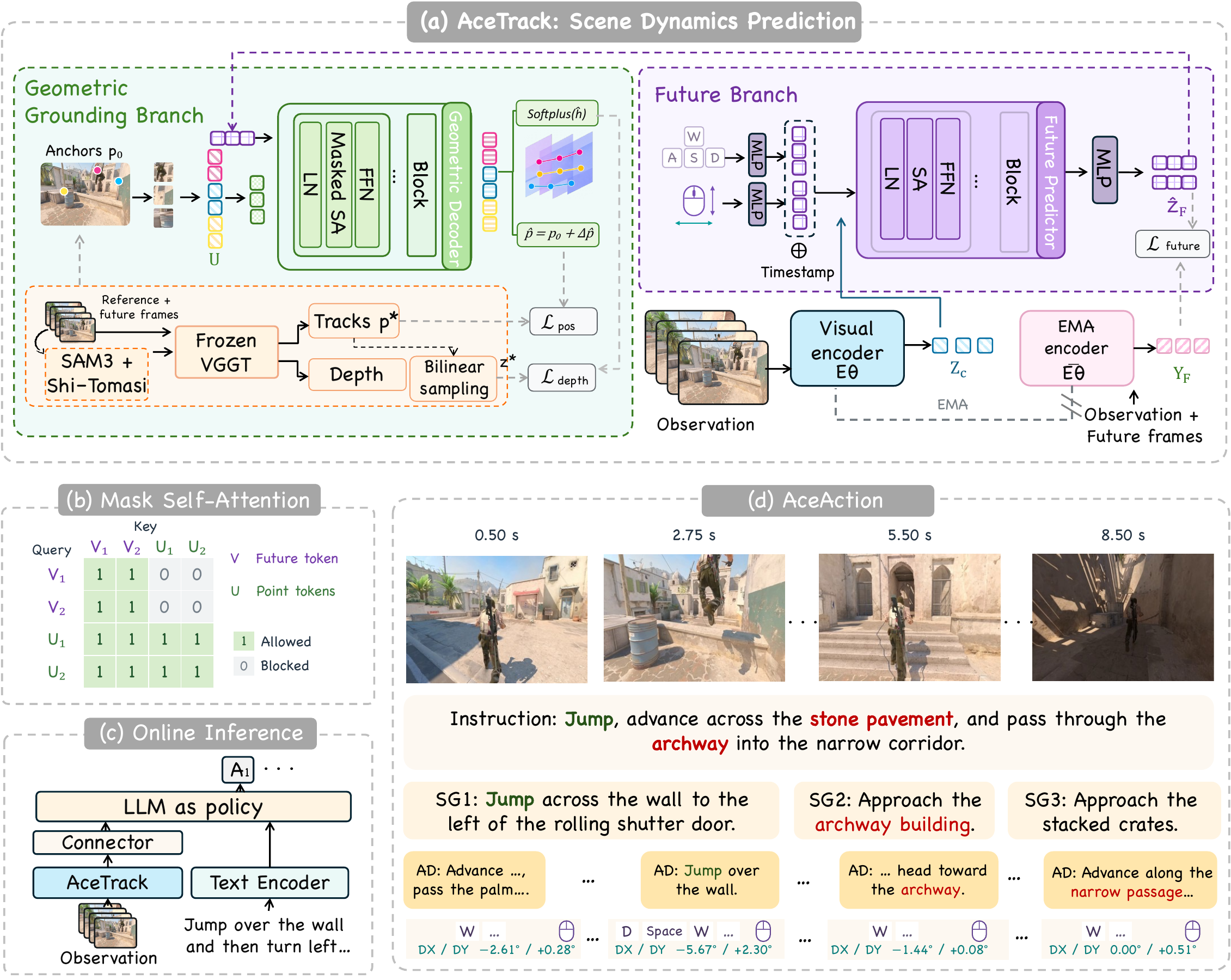}
    \vspace{-0.3em}
  \caption{\textbf{Overview of AcePlayer.}
AceTrack predicts future features $\widehat Z_{\mathcal F}$ from context features $Z_{\mathcal C}$ and actions, using EMA-encoder future targets $Y_{\mathcal F}$ and point-position and depth supervision.
Its visual encoder supports instruction-conditioned control through a language backbone, while AceAction provides aligned training trajectories for representation and policy learning.}
    \label{fig:method}
    \vspace{-0.5em}
\end{figure*}

\noindent\textbf{Game-Playing Datasets and Benchmarks.}
Single-game resources include Minecraft datasets and agents~\cite{3367243.3367379,fan2022minedojo,milani2023bedd,baker2022video,lifshitz2023steve,wang2024jarvis} and densely aligned Counter-Strike records~\cite{guo2026egocs}.
NitroGen and Open-P2P extend data coverage across games but offer limited fine-grained instruction annotations~\cite{nitrogen,yue2026scaling}.
VideoGameBench and GameVerse focus on evaluating task completion rather than providing instruction--action supervision~\cite{zhang2025videogamebench,zhang2026gameverse}.
AceAction provides temporally aligned, hierarchical instruction--action annotations across 41 games to support the training of generalist game-playing agents.

\section{Method}
\label{sec:method}
\label{sec:aceplayer}

We study instruction-conditioned control in 3D games. Given a natural-language instruction $g$ and a window of current and recent visual observations $\mathcal O_t$, the agent generates an ordered sequence of keyboard-and-mouse actions:
\begin{equation}
    \mathcal A_t
    \sim \pi_{\psi}(\cdot \mid \mathcal O_t,g).
    \label{eq:control_formulation}
\end{equation}

Each action specifies active keys or buttons and horizontal and vertical mouse displacements, which are executed sequentially to update visual observations in a closed loop.

\textbf{AcePlayer} is a lightweight generalist agent that integrates an \textbf{AceTrack} visual encoder with an instruction-conditioned language backbone for closed-loop control (Fig.~\ref{fig:method}). Specifically, \textbf{AceTrack} learns geometric visual embeddings by pairing action-conditioned future embedding prediction with trajectory and depth supervision. Trained on temporally aligned trajectories and instructions from \textbf{AceAction}, AcePlayer aligns with these learned embeddings to autoregressively generate executable keyboard-and-mouse controls.

\subsection{AceTrack}
\label{sec:track_jepa}

AceTrack learns visual representations that track action-induced scene dynamics through two coupled branches.
The Future Branch predicts future visual features from context observations and recorded keyboard-and-mouse actions.
The Geometric Grounding Branch reconstructs point tracks and their associated depths from these predicted features.
Both branches jointly supervise the shared visual encoder.

\subsubsection{Future Branch}

Each training clip contains context observations $I_{\mathcal C}$ and future observations $I_{\mathcal F}$. The \textbf{Future Predictor} estimates future features from the context and recorded actions over the future intervals.

\noindent\textbf{Action and temporal encoding.}
For interval $k$, separate MLPs encode the multi-hot key state $b_k$ and mouse displacement $m_k=(\Delta x_k,\Delta y_k)$. A shared temporal embedding represents the interval boundaries and duration:
\begin{equation}
    \begin{aligned}
        u_k
        &= \phi_t([s_k-t_0,\ e_k-t_0,\ e_k-s_k]),\\
        A_k
        &= [
            \phi_b(b_k)+u_k+e_b,\;
            \phi_m(m_k)+u_k+e_m
        ],
    \end{aligned}
    \label{eq:action_temporal_encoding}
\end{equation}
where $s_k$ and $e_k$ are the interval boundaries, $t_0$ is the final context timestamp, and $e_b,e_m$ distinguish key and mouse tokens.

\noindent\textbf{Future embedding prediction.}
The visual encoder produces context features $Z_{\mathcal C}=E_{\theta}(I_{\mathcal C})$. After projection and the addition of spatiotemporal and visual-type embeddings, the Future Predictor integrates them with the encoded actions:
\begin{equation}
    \begin{aligned}
        H_{\mathcal C}
        &= \phi_v(Z_{\mathcal C})+E_{\mathrm{st}}+e_v,\\
        \widehat Z_{\mathcal F}
        &= P_{\mathrm{AC}}
        ([H_{\mathcal C},A_1,\ldots,A_K]),
    \end{aligned}
    \label{eq:future_prediction}
\end{equation}
where $K$ denotes the number of future intervals.

A target encoder $E_{\bar\theta}$ processes the complete clip to provide normalized future-feature targets:
\begin{equation}
    Y_{\mathcal F}
    =
    \operatorname{SG}
    \left(
        \operatorname{LN}
        \left(
            [E_{\bar\theta}
            (I_{\mathcal C\cup\mathcal F})]_{\mathcal F}
        \right)
    \right),
    \label{eq:future_target}
\end{equation}
where $\operatorname{SG}$ denotes stop-gradient and $\operatorname{LN}$ applies LayerNorm to each token. Following V-JEPA~2-AC~\cite{assran2025v}, $\mathcal L_{\mathrm{future}}$ is the mean absolute error between $\widehat Z_{\mathcal F}$ and $Y_{\mathcal F}$.

\subsubsection{Geometric Grounding Branch}

We ground predicted embeddings in 3D scene geometry by supervising anchor image positions and depths, capturing both lateral motion and depth changes.

\noindent\textbf{Offline geometric annotation.}
SAM3~\cite{ICLR2026_e0982cbc} and Shi--Tomasi corner detection~\cite{323794} select spatially distributed anchors on players, objects, and environmental structures in the final context frame. A frozen VGGT~\cite{wang2025vggt} jointly processes this reference frame and the future observations. Its tracking head estimates corresponding image positions, at which we bilinearly sample the predicted depth maps. Detailed annotation is in Supplementary Sec. B.

For anchor $i$ and future interval $k$, the target contains an image position $p_{ik}\in\mathbb R^2$, depth $z_{ik}>0$, validity mask $m_{ik}$, and quality weight $q_{ik}$. Validity and weighting depend on visibility, tracking confidence, image boundaries, and depth confidence. Positions are normalized by image dimensions, and all frames share a depth scale derived from reliable reference-frame pixels.

\noindent\textbf{3D geometric decoding.}
We bilinearly sample local features at each initial anchor $p_{i0}$ from the final context feature map. Their projections are combined with Fourier coordinate encodings, future-time encodings, and point-type embeddings to form point tokens $U$. Projected future features $\widehat Z_{\mathcal F}$ receive spatiotemporal encodings to form $V_{\mathcal F}$.

The \textbf{Geometric Decoder}, a Transformer with masked self-attention and a pointwise output projection, predicts image displacements and depths:
\begin{equation}
    \begin{aligned}
        (\widehat{\Delta P},\widehat H)
        &= D_{\mathrm{track}}([V_{\mathcal F},U]),\\
        \widehat p_{ik}
        &= p_{i0}+\widehat{\Delta p}_{ik},\\
        \widehat z_{ik}
        &= \operatorname{Softplus}(\widehat h_{ik}).
    \end{aligned}
    \label{eq:trajectory_decoding}
\end{equation}
All displacements are relative to the same initial anchor, and Softplus ensures positive depth. Point tokens attend to both future embedding tokens and point tokens, while future embedding tokens attend only to one another to prevent anchor-level information leakage.

\noindent\textbf{Geometric losses.}
We apply Smooth L1 to the image-position endpoint error and the log-depth difference:
\begin{equation}
    \begin{aligned}
        \ell^{\mathrm{pos}}_{ik}
        &=
        \operatorname{SmoothL1}_{\delta_p}
        \left(
            \|\widehat p_{ik}-p_{ik}\|_2
        \right),\\
        \ell^{\mathrm{depth}}_{ik}
        &=
        \operatorname{SmoothL1}_{\delta_z}
        \left(
            \log(\widehat z_{ik}+\epsilon)
            -\log(z_{ik}+\epsilon)
        \right),
    \end{aligned}
    \label{eq:trajectory_losses}
\end{equation}
where $\delta_p,\delta_z$ are transition parameters and $\epsilon$ provides numerical stability.
Valid targets are grouped into small, medium, and large motions according to $\|p_{ik}-p_{i0}\|_2$. Detailed discussion is in Supplementary Sec. B.

\noindent\textbf{Joint representation learning.}
The two branches jointly supervise the visual encoder through
\begin{equation}
    \mathcal L_{\mathrm{AceTrack}}
    =
    \mathcal L_{\mathrm{future}}+
   \lambda_{\mathrm{pos}}\mathcal L_{\mathrm{pos}}
     +\lambda_{\mathrm{depth}}\mathcal L_{\mathrm{depth}}.
    \label{eq:track_jepa_objective}
\end{equation}

After each optimization step, the target encoder is updated through an exponential moving average:
\begin{equation}
    \bar\theta
    \leftarrow
    \mu\bar\theta+(1-\mu)\theta,
    \label{eq:ema_update}
\end{equation}
where $\theta$ denotes the updated visual encoder parameters and $\mu$ is the EMA momentum.
\begin{figure*}[t]
    \centering
    \includegraphics[width=\textwidth]{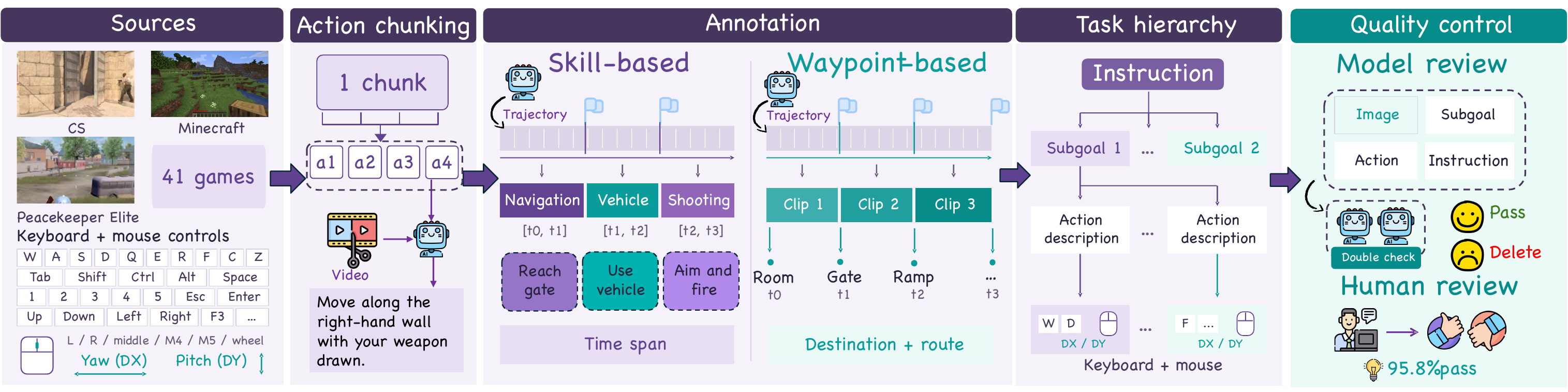}
    \vspace{-1.2em}
    \caption{\textbf{AceAction data construction.} Action descriptions, skills, and waypoints support subgoal annotation and task-level instruction composition. Alignment checks, independent verification by two models, and a sampled human audit assess annotation quality.}
    \label{fig:data_construction}
    \vspace{-0.6em}
\end{figure*}

\subsection{AcePlayer: From Visual Representations to Actions}
\label{sec:control_policy}

The AceTrack encoder $E_{\theta}$ and connector $C_{\eta}$ map observations $\mathcal O_t$ into visual tokens. Conditioned on these tokens and the task instruction $g$, the language backbone produces an action sequence:
\begin{equation}
    \mathcal A_t
    = \operatorname{LLM}_{\omega}
    \bigl(C_{\eta}(E_{\theta}(\mathcal O_t)),g\bigr).
    \label{eq:autoregressive_control}
\end{equation}

\noindent\textbf{Closed-loop execution.}
Generated sequences are parsed into keyboard-and-mouse controls and executed in order; updated observations condition the next prediction. Deployment uses the visual encoder, connector, and language backbone. The Future Predictor and Geometric Decoder are only used for representation training.

\subsection{AceAction: Cross-Game Data Construction}
\label{sec:aceaction}

\noindent\textbf{Overview.}
AceAction covers 41 games, comprising approximately 5,979 hours of gameplay, 5.48M task instruction instances, 11.74M subgoal instances, and 340.34M keyboard-and-mouse actions. It combines directly collected gameplay from Peacekeeper Elite and Valorant with public recordings from CS:GO/CS2, Open-P2P, and VPT. As shown in Fig.~\ref{fig:data_construction}, we convert these observation--action trajectories into hierarchical supervision in three stages:

\noindent\textbf{(1) Action descriptions, skills, and waypoints.}
We group consecutive actions into annotation units and use Qwen3.8-27B~\cite{qwen38} to generate action descriptions from the associated observations and recorded controls. Sliding windows provide context for assigning skill labels to temporal spans. For navigation, a separate window identifies arrival events at recognizable locations, recording each accepted waypoint's descriptive name and source frame.

\noindent\textbf{(2) Subgoal and task instruction construction.}
Using these action annotations alongside observations and actions, the model groups consecutive units serving a coherent objective into subgoals. A new subgoal begins when the objective or interaction target changes, and confirmed continuations across windows are merged. Adjacent subgoals from the same trajectory are then composed in execution order into an overall task instruction. Each sample retains the task--subgoal--action hierarchy, skill labels, and temporal boundaries aligned with the original image--action sequence.

\noindent\textbf{(3) Quality verification.}
We check the resulting hierarchy for annotation completeness, valid temporal boundaries, and alignment with the source trajectories. GLM-5.3 Flash~\cite{glm5team2026glm5vibecodingagentic} and Qwen3.8-27B independently verify visual grounding and action consistency at every annotation level, retaining only samples approved by both. A sampled human audit yields a 95.8\% pass rate across independent reviewer assessments. Detailed dataset statistics, data distributions, comparisons with existing datasets, and verification procedures are provided in the supplementary Sec. A.
\subsection{Training a Generalist Game Agent}
\label{sec:training}

We train AcePlayer through representation pretraining, visual--language alignment, and action fine-tuning.

\noindent\textbf{Stage 1: Representation pretraining.}
We jointly train the visual encoder, Future Predictor, and Geometric Decoder on AceAction prediction samples using Eq.~\eqref{eq:track_jepa_objective}. Frozen VGGT supplies offline geometric annotation, and the EMA encoder supplies future-feature targets. The learned visual encoder initializes the control policy.

\noindent\textbf{Stage 2: Visual--language alignment.}
We freeze the visual encoder and jointly train the visual connector and language backbone on short-video question--answer pairs from LLaVA-Video~\cite{zhang2024llava}. Autoregressive answer supervision aligns AceTrack features with the language backbone.

\noindent\textbf{Stage 3: Action fine-tuning.}
We freeze the visual encoder and connector, and fine-tune only the language backbone using autoregressive supervision of recorded actions. The mixture contains 85\% AceAction examples and 15\% GameQA~\cite{tong2026game}, Embodied Reasoner~\cite{zhang2026embodied}, and LLaVA-Video~\cite{zhang2024llava} examples combined. Cross-game demonstrations train a shared instruction-conditioned policy, while auxiliary examples support visual understanding and reasoning.

\section{Experiment}

\begin{table*}[t]
    \centering
    \caption{\textbf{Success rates on MCU Mini (30 tasks) and All (800+ tasks).}
We report average success rates (ASR, \%, higher is better) for embodied, combat, and GUI tasks.}
    \label{tab:mcu_results}
    \small
    \setlength{\tabcolsep}{3pt}
    \renewcommand{\arraystretch}{1.12}
    \definecolor{mcugroupgray}{gray}{0.93}
    \newcommand{\mcutaskicon}[1]{\makebox[1.42em][c]{\raisebox{-0.20em}{#1}}\hspace{0.24em}}
    \newcommand{\mcuasr}[2]{$#1\,{\scriptstyle\pm #2}$}
    \begin{tabular*}{\textwidth}{@{\extracolsep{\fill}}l*{8}{c}@{}}
        \toprule
        \multirow{2}{*}{\textbf{Model}}
        & \multicolumn{2}{c}{\mcutaskicon{\includegraphics[width=1.14em,height=1.08em,keepaspectratio]{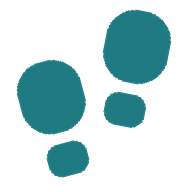}}\textbf{Embodied Tasks}}
        & \multicolumn{2}{c}{\mcutaskicon{\includegraphics[width=1.14em,height=1.08em,keepaspectratio]{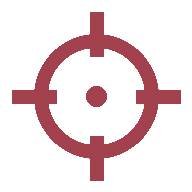}}\textbf{Combat Tasks}}
        & \multicolumn{2}{c}{\mcutaskicon{\includegraphics[width=1.14em,height=1.08em,keepaspectratio]{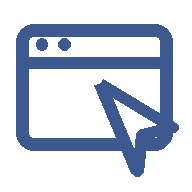}}\textbf{GUI Tasks}}
        & \multicolumn{2}{c}{\textbf{Avg.}} \\
        \cmidrule(lr){2-3}
        \cmidrule(lr){4-5}
        \cmidrule(lr){6-7}
        \cmidrule(lr){8-9}
        & Mini & All & Mini & All & Mini & All & Mini & All \\
        \midrule
        \rowcolor{mcugroupgray}[0pt][0pt]
        \multicolumn{9}{@{}l@{}}{\strut\textbf{Vision--Language Models}} \\
       GPT-6.1-sol~\cite{openai2026gpt61sol}
& \mcuasr{60.0}{18.0} & \mcuasr{50.1}{13.0}
& \mcuasr{20.0}{17.3} & \mcuasr{13.5}{13.0}
& \mcuasr{38.0}{36.3}  & \mcuasr{10.0}{10.0}
& 39.3 & 24.5 \\
        Qwen3.5-2B~\cite{qwen3.5}
        & \mcuasr{4.0}{12.0} & \mcuasr{2.8}{9.8} & \mcuasr{0.0}{0.0} & \mcuasr{1.2}{4.8}
        & \mcuasr{0.0}{0.0} & \mcuasr{0.0}{0.0} & 1.3 & 1.4 \\
         Qwen3.5-2B (FT)~\cite{qwen3.5}
        & \mcuasr{56.0}{12.0} & \mcuasr{45.8}{23.2} & \mcuasr{39.0}{12.2} & \mcuasr{31.8}{22.1}
        &\mcuasr{33.0}{13.5} & \mcuasr{39.2}{20.0}& 42.7 & 38.9 \\

        \addlinespace[2pt]
        \rowcolor{mcugroupgray}[0pt][0pt]
        \multicolumn{9}{@{}l@{}}{\strut\textbf{Game Agents}} \\
        JARVIS-VLA~\cite{li2025jarvis}
        & \mcuasr{31.0}{12.7} & \mcuasr{30.0}{35.4}
        & \mcuasr{18.3}{5.2}  & \mcuasr{18.5}{22.7}
        & \mcuasr{25.3}{5.7}  & \mcuasr{25.1}{23.9}
        & 24.9 & 24.5 \\
        OpenHA~\cite{wang2025openha}
        & \mcuasr{37.0}{15.9} & \mcuasr{30.1}{13.9}
        & \mcuasr{40.0}{19.6} & \mcuasr{31.9}{13.7}
        & \mcuasr{33.3}{13.3} & \mcuasr{32.5}{9.2}
        & 36.8 & 31.5 \\
        GameWAM~\cite{guo2026gamewam}
        & \mcuasr{70.0}{32.2} & \mcuasr{47.5}{36.0}
        & \mcuasr{39.0}{25.9} & \mcuasr{32.2}{30.2}
        & \mcuasr{43.0}{32.9} & \mcuasr{60.0}{38.6}
        & 50.7 & 46.6 \\
        3A-VLA~\cite{zhou20263avla}
        & \mcuasr{40.6}{3.2} & \mcuasr{33.5}{2.6}
        & \mcuasr{45.9}{3.5} & \mcuasr{35.4}{2.9}
        & \mcuasr{34.7}{2.7} & \mcuasr{34.8}{2.6}
        & 40.4 & 34.6 \\
        Open-P2P~\cite{yue2026scaling}
        & \mcuasr{1.5}{0.6} & \mcuasr{7.0}{15.2}  & \mcuasr{5.3}{1.5} & \mcuasr{0.4}{2.8}  & \mcuasr{0.4}{0.1} & \mcuasr{0.0}{0.0} & 2.4 & 2.5 \\
        \addlinespace[2pt]
        \midrule

        \textbf{AcePlayer-2B}
& \mcuasr{71.0}{28.9} & \mcuasr{58.9}{30.1}
& \mcuasr{53.0}{22.9} & \mcuasr{59.2}{33.6}
& \mcuasr{59.8}{35.6} & \mcuasr{53.4}{34.7}
& \textbf{61.3} & \textbf{57.2} \\
        \bottomrule
    \end{tabular*}
\end{table*}

\begin{table*}[t]
    \centering
    \caption{\textbf{Task success rate (\%).}
    Avg. is the mean across the three games in each domain.
   }
    \label{tab:main_results}
    \small
    \setlength{\tabcolsep}{3pt}
    \renewcommand{\arraystretch}{1.12}
    \begin{tabular*}{\textwidth}{@{\extracolsep{\fill}}l*{8}{c}@{}}
        \toprule
        \multirow{2}{*}{\textbf{Model}}
        & \multicolumn{4}{c}{\textbf{In-domain}}
        & \multicolumn{4}{c}{\textbf{Out-of-domain}} \\
        \cmidrule(lr){2-5} \cmidrule(lr){6-9}
        & \gamehead{\includegraphics[height=1.35em]{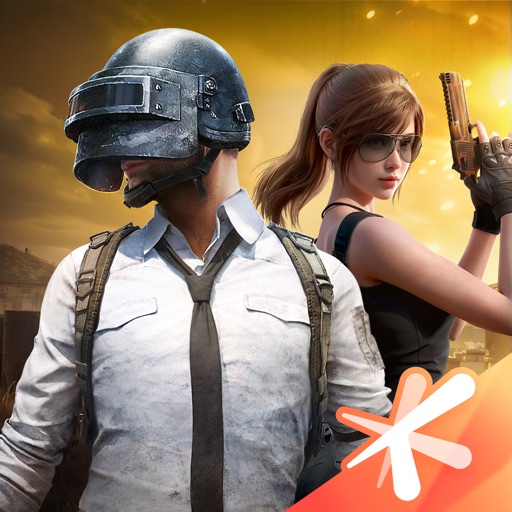}}{\shortstack{Peacekeeper\\Elite}}
        & \gamehead{\includegraphics[height=1.35em]{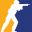}}{\shortstack{Counter-\\Strike}}
        & \gamehead{\includegraphics[height=1.35em]{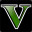}}{GTA5}
        & \textbf{Avg.}
        & \gamehead{\includegraphics[height=1.35em]{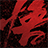}}{\shortstack{Black Myth:\\Wukong}}
        & \gamehead{\includegraphics[height=1.35em]{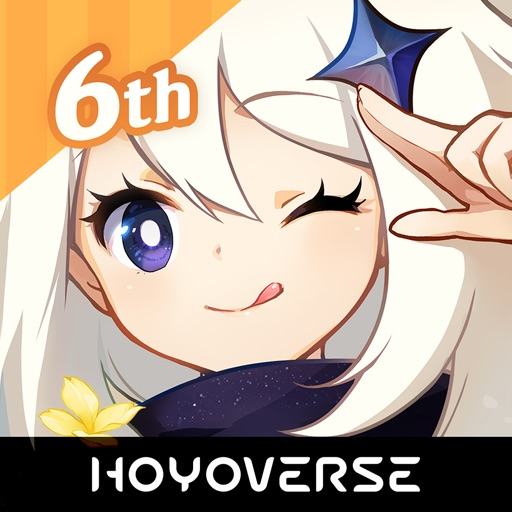}}{\shortstack{Genshin\\Impact}}
        & \gamehead{\includegraphics[height=1.35em]{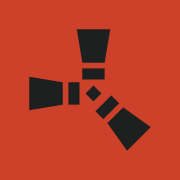}}{Rust}
        & \textbf{Avg.} \\
        \midrule
        \rowcolor{acegroupbg}[0pt][0pt]
        \multicolumn{9}{@{}l@{}}{\strut\textbf{Vision--Language Models}} \\
        GPT-6.1-sol~\cite{openai2026gpt61sol}
        & $24.20\,{\scriptstyle\pm 2.61}$ & $34.60\,{\scriptstyle\pm 3.44}$ & $29.60\,{\scriptstyle\pm 4.67}$ & 29.47
        & $27.80\,{\scriptstyle\pm 2.05}$ & $21.60\,{\scriptstyle\pm 3.35}$ & $20.00\,{\scriptstyle\pm 3.56}$ & 23.13 \\
        Qwen3.5-2B~\cite{qwen3.5}
        & $9.80\,{\scriptstyle\pm 4.64}$ & $7.80\,{\scriptstyle\pm 1.34}$ & $8.60\,{\scriptstyle\pm 1.71}$ & 8.73
        & $8.20\,{\scriptstyle\pm 1.56}$ & $9.60\,{\scriptstyle\pm 2.19}$ & $7.40\,{\scriptstyle\pm 1.95}$ & 8.40 \\
        Qwen3.5-2B (FT)~\cite{qwen3.5}
        & $25.40\,{\scriptstyle\pm 2.55}$ & $20.20\,{\scriptstyle\pm 1.92}$ & $22.20\,{\scriptstyle\pm 2.55}$ & 22.60
        & $15.00\,{\scriptstyle\pm 2.00}$ & $14.60\,{\scriptstyle\pm 2.19}$ & $17.20\,{\scriptstyle\pm 4.87}$ & 15.60 \\
        \addlinespace[2pt]
        \rowcolor{acegroupbg}[0pt][0pt]
        \multicolumn{9}{@{}l@{}}{\strut\textbf{Game Agents}} \\
        JARVIS-VLA~\cite{li2025jarvis}
        & $3.40\,{\scriptstyle\pm 3.08}$ & $2.60\,{\scriptstyle\pm 1.71}$ & $1.40\,{\scriptstyle\pm 1.47}$ & 2.47
        & $1.60\,{\scriptstyle\pm 1.14}$ & $1.80\,{\scriptstyle\pm 1.14}$ & $1.40\,{\scriptstyle\pm 1.14}$ & 1.60 \\
        OpenHA~\cite{wang2025openha}
        & $3.40\,{\scriptstyle\pm 1.67}$ & $3.40\,{\scriptstyle\pm 1.14}$ & $5.20\,{\scriptstyle\pm 2.59}$ & 4.00
        & $2.80\,{\scriptstyle\pm 1.56}$ & $2.40\,{\scriptstyle\pm 1.14}$ & $1.60\,{\scriptstyle\pm 1.52}$ & 2.27 \\
        GameWAM~\cite{guo2026gamewam}
        & $6.80\,{\scriptstyle\pm 1.48}$ & $4.40\,{\scriptstyle\pm 1.14}$ & $4.00\,{\scriptstyle\pm 1.58}$ & 5.07
        & $6.40\,{\scriptstyle\pm 2.34}$ & $2.80\,{\scriptstyle\pm 1.48}$ & $3.00\,{\scriptstyle\pm 1.87}$ & 4.07 \\
        Open-P2P-1.2B~\cite{yue2026scaling}
        & $0.40\,{\scriptstyle\pm 0.55}$ & $0.20\,{\scriptstyle\pm 0.45}$ & $0.00\,{\scriptstyle\pm 0.00}$ & 0.20
        & $0.20\,{\scriptstyle\pm 0.45}$ & $0.00\,{\scriptstyle\pm 0.00}$ & $0.00\,{\scriptstyle\pm 0.00}$ & 0.07 \\
        3A-VLA~\cite{zhou20263avla}
        & $23.20\,{\scriptstyle\pm 1.48}$ & $13.00\,{\scriptstyle\pm 3.08}$ & $14.40\,{\scriptstyle\pm 1.52}$ & 16.87
        & $12.00\,{\scriptstyle\pm 2.65}$ & $11.20\,{\scriptstyle\pm 2.95}$ & $12.80\,{\scriptstyle\pm 3.11}$ & 12.00 \\
        \midrule
        \textbf{AcePlayer-2B}
        & $\textbf{38.00}\,{\scriptstyle\pm 2.00}$ & $\textbf{40.00}\,{\scriptstyle\pm 1.87}$ & $\textbf{36.40}\,{\scriptstyle\pm 1.58}$ & \textbf{38.13}
        & $\textbf{31.40}\,{\scriptstyle\pm 1.48}$ & $\textbf{30.60}\,{\scriptstyle\pm 1.82}$ & $\textbf{32.60}\,{\scriptstyle\pm 2.17}$ & \textbf{31.53} \\
        \bottomrule
    \end{tabular*}
\end{table*}

\subsection{Experimental Setup}
\noindent \textbf{Implementation Details.}
The Geometric Decoder and Future Predictor each use a six-layer Transformer.
We set $\lambda_{\mathrm{pos}}=\lambda_{\mathrm{depth}}=0.5$ and use Qwen3.5-2B as the language backbone.
We reserve 20\% of AceAction for validation, checkpoint selection, and representation probing.
All open-source models are evaluated on a single NVIDIA H200 GPU under identical hardware conditions. Supplementary Sec.~C.1 provides details on action tokenization and filtering of VGGT-generated annotations, discusses the loss weights $\lambda_{\mathrm{pos}}$ and $\lambda_{\mathrm{depth}}$, and reports each model's inference latency.

\noindent \textbf{Evaluation models.}
We compare AcePlayer with general-purpose VLMs (GPT-6.1-sol and Qwen3.5-2B) and game agents (JARVIS-VLA, GameWAM, Open-P2P, OpenHA, and 3A-VLA).
For Qwen3.5-2B with a SigLIP encoder, we evaluate the original and a version fine-tuned on AceAction, denoted Qwen3.5-2B (FT).
The general-purpose VLMs and AcePlayer generate five consecutive actions every 250 ms using the current observation and frames from 0.5, 1.0, and 1.5 seconds earlier.
Unless otherwise specified, we follow the evaluation settings of each model's released version.
Supplementary Sec.~C.2 reports comparisons with JEPA-based models and versions of 3A-VLA and Open-P2P fine-tuned on AceAction.

\noindent \textbf{Evaluation protocol.}
Following GameWAM~\cite{guo2026gamewam}, we evaluate AcePlayer on the full MCU-Bench suite~\cite{zheng2023mcu}, covering embodied, GUI, and combat tasks.
We further assess instruction following and cross-game generalization on six games.
The in-domain suite includes Counter-Strike, Peacekeeper Elite, and GTA5; the out-of-domain suite includes Black Myth: Wukong, Genshin Impact, and Rust, all excluded from AceAction and Stage 2/3 training.
Each game contains 100 tasks spanning combat, interaction, and navigation, as applicable to its mechanics.
We adapt the GameVerse codebase~\cite{zhang2026gameverse} to support our agent's output format and will release the adapted framework for 3D game-agent evaluation.
Following 3A-VLA~\cite{zhou20263avla} and Lumine~\cite{tan2025lumine}, all models share the same evaluation episodes.
For each of the six games, we repeat the full task set five times per model and report task success rates.
Following prior work~\cite{karmann2026motionjepa,mur2026v,simeoni2025dinov3}, we further evaluate AceTrack's ability to capture action-induced scene dynamics and 3D spatial structure, as well as the utility of its representations for closed-loop control.
Further details are provided in the supplementary material.

\begin{figure*}[t]
    \centering
    \includegraphics[width=0.95\linewidth]{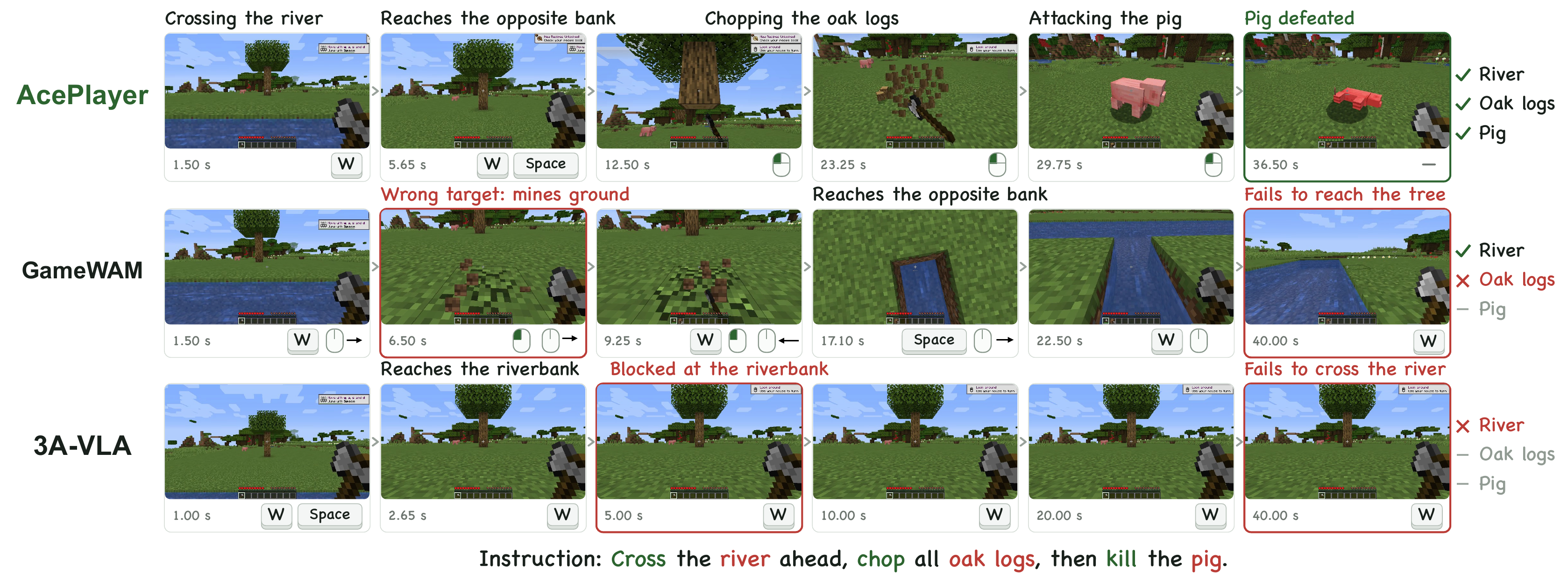}
    \vspace{-0.8em}
    \caption{\textbf{Qualitative comparison on Minecraft task.}
Given the instruction ``Cross the river ahead, chop all oak logs, then kill the pig,'' AcePlayer completes all three subtasks.
GameWAM deviates from the intended target, mistakenly mines the ground, and fails to reach the tree after crossing the river.
3A-VLA remains blocked at the riverbank and fails to cross, preventing progress to subsequent subtasks.
   }
    \label{fig:vis}
    \vspace{-0.8em}
\end{figure*}

\subsection{Main Results}

\noindent \textbf{MCU Benchmark.}
AcePlayer leads the compared methods in average ASR on MCU All (Tab.~\ref{tab:mcu_results}).
It achieves 57.2\%, improving over GameWAM by 10.6 points.
On Combat All, it reaches 59.2\%, surpassing 3A-VLA by 23.8 points and demonstrating strong combat control.

\noindent \textbf{In-Domain Control.}
AcePlayer achieves the highest task success rates on Peacekeeper Elite, Counter-Strike, and GTA5 (Tab.~\ref{tab:main_results}).
It improves over GPT-6.1-sol by 8.67 points.

\noindent \textbf{Out-of-Domain Generalization.}
We further evaluate AcePlayer on Black Myth: Wukong, Genshin Impact, and Rust.
AcePlayer leads the compared methods on all three games, achieving 31.53\% average success and exceeding GPT-6.1-sol by 8.40 points (Tab.~\ref{tab:main_results}).
We also conduct models on GameVerse~\cite{zhang2026gameverse} in the Supplementary Sec. C.3.

\noindent \textbf{Qualitative Comparison.}  As shown in Fig.~\ref{fig:vis}, we present a Minecraft example with the instruction ``Cross the river ahead, chop all oak logs, then kill the pig.'' Only our model successfully completes all subtasks.

\subsection{Ablation Study and Representation Analysis}

\begin{table}[t]
    \centering
    \caption{\textbf{Ablation study of AcePlayer.}
    Task success rates (\%) on MCU Mini and in-domain/out-of-domain games.
    FT denotes fine-tuning during Stages 2 and 3.}
    \label{tab:ablation}
    \small
    \setlength{\tabcolsep}{4pt}
    \renewcommand{\arraystretch}{1.12}
    \resizebox{\columnwidth}{!}{\begin{tabular}{@{}lccc@{}}
        \toprule
        \textbf{Variant}
        & \shortstack{\textbf{MCU Mini}\\Overall SR}
        & \shortstack{\textbf{In-domain}\\Overall SR}
        & \shortstack{\textbf{Out-of-domain}\\Overall SR} \\
        \midrule
        \textbf{AcePlayer (full)} & \textbf{61.3} & \textbf{38.13} & \textbf{31.53} \\
        \midrule
        \multicolumn{4}{@{}l@{}}{\textbf{Encoder replacements}} \\
        \quad SigLIP (orig.)       &42.7 & 22.60 & 15.60 \\
        \quad SigLIP (FT)          & 45.0 & 23.33 & 18.80 \\
        \quad V-JEPA 2.1 (orig.)   & 46.7 & 23.67 & 16.20 \\
        \quad V-JEPA 2.1 (masking) & 49.3 & 25.87 & 19.40 \\
        \midrule
        \multicolumn{4}{@{}l@{}}{\textbf{Branch ablations}} \\
        \quad w/o Geom. Branch  & 49.0 & 26.13 & 20.47 \\
        \quad w/o Future Branch & 55.3 & 31.33 & 23.80 \\
        \quad w/o Action-conditioned & 53.3  & 27.33 & 20.67 \\
        \quad w/o Depth loss    & 56.7 & 35.20 & 29.60 \\

        \quad w/o Mask Attn.    & 58.0 & 31.73 & 25.20 \\
        \bottomrule
    \end{tabular}}
    \vspace{-0.8em}
\end{table}

\begin{figure}[t]
    \centering

    \begin{subfigure}{\linewidth}
        \centering
        \includegraphics[width=0.95\linewidth]{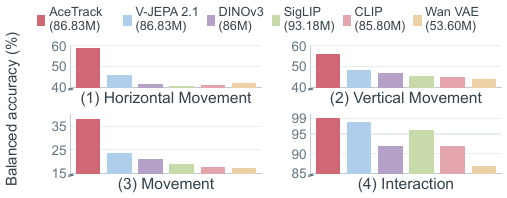}
        \vspace{-0.2em}
        \caption{\textbf{Linear-probe balanced accuracy for
            horizontal camera rotation, vertical camera rotation,
            player movement, and world interaction.}}
        \label{fig:encoder}
    \end{subfigure}

    \par\vspace{-0.0em}

    \begin{subfigure}{\linewidth}
        \centering
        \includegraphics[width=\linewidth]{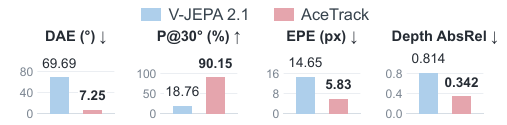}
        \vspace{-0.8em}
        \caption{\textbf{Point-motion prediction and depth estimation.}
            DAE measures displacement angular error
            (degrees, $\downarrow$).
            P@30$^\circ$ is the fraction of points with angular error
            $\leq 30^\circ$ ($\uparrow$).
            EPE measures endpoint error (pixels, $\downarrow$).
            Depth AbsRel is the mean absolute relative depth error
            on Minecraft scenes ($\downarrow$).}
        \label{fig:track_jepa_motion}
    \end{subfigure}

    \vspace{-0.8em}
    \caption{\textbf{Evaluation of visual representations.}}
    \label{fig:representation_evaluation}
\end{figure}

\noindent\textbf{Can the learned representations improve downstream
agent performance?}
We evaluate AceTrack's transfer by replacing AcePlayer's visual encoder while keeping the language backbone, policy training data, and other training settings fixed. Alternatives include V-JEPA 2.1 (original or adapted with spatiotemporal masking) and Qwen's SigLIP (original or fine-tuned during Stages 2 and 3). In Tab.~\ref{tab:ablation}, AceTrack outperforms the strongest encoder baseline by 12.27 and 12.13 points in-domain and out-of-domain, respectively. Additional single-factor ablations on motion-stratified grouping and loss weights are provided in Supplementary Sec.~C.5.
We evaluate the contributions of both branches. When removing the Future Branch, we replace the predicted future features with features extracted directly from actual future frames during pretraining. This reduces in-domain and out-of-domain success rates by 6.80 points and 7.73 points, respectively. Removing the Geometric Grounding Branch reduces the corresponding success rates by 12.00 points and 11.07 points.

\noindent\textbf{What information is captured by the learned representations?}
We examine action-relevant information, point motion, and depth through
complementary evaluations in Fig.~\ref{fig:encoder}
and Fig.~\ref{fig:track_jepa_motion}.
(1) \emph{scene dynamic information.}
We compare AceTrack with V-JEPA 2.1~\cite{mur2026v},
DINOv3~\cite{simeoni2025dinov3}, SigLIP~\cite{zhai2023sigmoid},
CLIP~\cite{radford2021learning}, and Wan VAE~\cite{kingma2013auto,wan2025wanopenadvancedlargescale}.
Each encoder is frozen, and linear classifiers are trained to predict horizontal camera rotation, vertical camera rotation, player movement, and world interaction.
AceTrack achieves the highest balanced accuracy on all four tasks
(Fig.~\ref{fig:encoder}), suggesting it captures motion-related information more effectively.
Probing details appear in Supplementary Sec.~C.5.
(2) \emph{Point motion and depth.}
For point-motion prediction, we compare AceTrack with V-JEPA 2.1 (adapted with spatiotemporal masking)
using the same trained trajectory head.
AceTrack reduces DAE from $69.69^\circ$ to $7.25^\circ$ and EPE
from $14.65$ to $5.83$ pixels (relative reductions
of $89.6\%$ and $60.2\%$, respectively).
P@30$^\circ$ increases from $18.76\%$ to $90.15\%$, a gain of
$71.39$ percentage points.
These results indicate more accurate predictions of motion
direction and endpoint location.
We further evaluate depth estimation on Minecraft scenes generated using fixed seeds.
Ground-truth depth and camera angles come directly from Minecraft
(see Supplementary Sec.~C.5 for evaluation protocol).
AceTrack reduces AbsRel from $0.814$ to $0.342$, an absolute
decrease of $0.472$ and a relative reduction of $58.0\%$.
Together, these evaluations provide evidence of improved spatial
information in motion prediction and depth estimation
(Fig.~\ref{fig:track_jepa_motion}).
Motion prediction errors for dynamic objects, including enemies and
animals, and static objects are reported separately in
Supplementary Sec.~C.5.

\begin{figure}[t]
    \centering
    \includegraphics[width=0.85\linewidth]{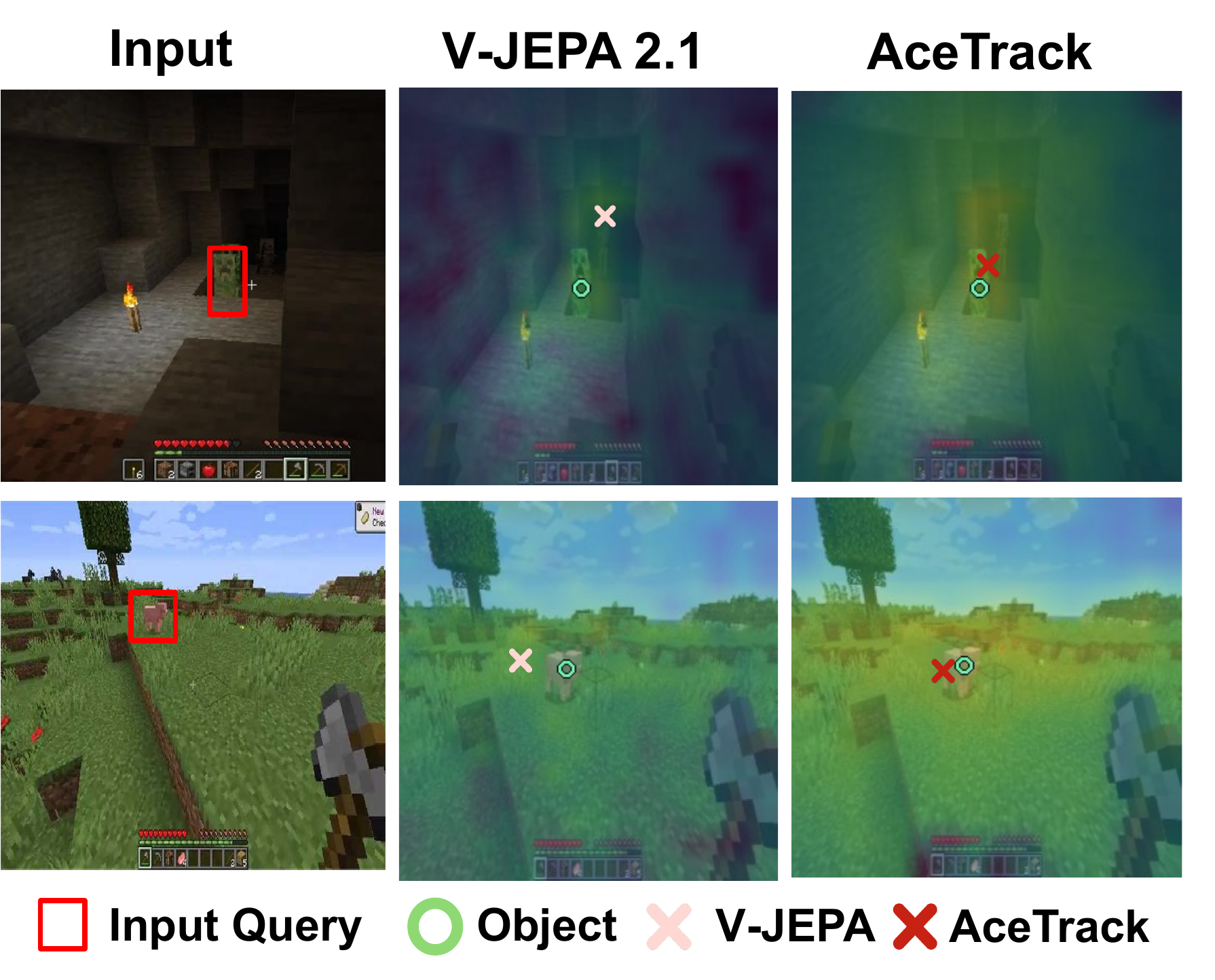}
    \vspace{-0.3em}
    \caption{\textbf{Cross-frame target correspondence in combat scenes.} Red boxes mark query targets in earlier frames; green circles mark target centers in later frames.
Pink and red crosses indicate response peaks of V-JEPA 2.1 and AceTrack, respectively, with AceTrack's peaks closer to the targets.}

\label{fig:track_jepa_attention}
    \vspace{-0.3em}
\end{figure}

\noindent\textbf{How do these representation properties support
closed-loop gameplay?}
We examine whether the spatial information captured by AceTrack
benefits closed-loop control. Our control baseline combines the
original V-JEPA 2.1 encoder with the same Qwen backbone and is trained
on AceAction using the same policy-training settings.
Detailed experimental settings are provided in the supplementary
material.
\emph{(1) Target correspondence.}
In 40 closed-loop combat tasks, replacing the baseline encoder
with AceTrack improves task success rate by 35.0 points.
To further examine target localization, we extract cross-frame
correspondence heatmaps from these examples.
As shown in
Fig.~\ref{fig:teaser} and Fig.~\ref{fig:track_jepa_attention}, AceTrack's response peaks lie closer to the annotated target centers than those of V-JEPA 2.1, with mean correspondence error decreasing from $18.58$ to $7.71$ pixels. These observations suggest that improved target localization across frames supports more effective control.
\emph{(2) Spatially constrained interaction.}
On the 46 MCU embodied tasks with target blocks located 3--5 blocks from the spawn point, AcePlayer improves closed-loop task success by 10.87 points over the baseline and reduces the number of steps to completion by $18.6\%$ on trials successfully completed by both models (see Supplementary Sec.~C.5 for details).

\subsection{Robustness}
Supplementary Sec.~C.6 further evaluates (1) AcePlayer's instruction-following ability by varying instructions for the same observation, (2) its ability to handle unexpected events during execution, and (3) its transfer to real-world scenarios.
We also analyze the effects of data mixing ratios during training in Supplementary Sec.~C.5.

\section{Conclusion}
We presented AcePlayer, a generalist 3D gaming agent built on action-conditioned dynamics representations. AceTrack learns these representations through future feature prediction and geometric supervision, while AceAction provides aligned gameplay data across 41 games for representation and policy learning. Combined with a 2B-parameter language backbone, AcePlayer achieves improved task success on MCU, in-domain games, and unseen games. Representation analyses further show gains in target correspondence, point-motion prediction, and depth estimation, supporting dynamics representation learning for cross-game control.

{\small
  \bibliographystyle{ieeenat_fullname}
  \bibliography{main}
}

\end{document}